\documentclass[runningheads]{llncs}
\usepackage[T1]{fontenc}
\usepackage{microtype}
\usepackage{graphicx,booktabs,amsmath,amssymb,xcolor}
\usepackage{adjustbox}
\usepackage[hidelinks]{hyperref}
\begin{document}
\raggedbottom
\title{Few-Shot Backdoors in Radiology Report Generation}
\titlerunning{Few-Shot Backdoors in Report Generation}
\author{Johnpaul Ogah}
\authorrunning{J. Ogah}
\institute{Independent Researcher}
\maketitle

\begin{abstract}
Hospitals may hand an outside provider the training of a small adapter that adapts a radiology report generator to a few dozen of their studies. Few-shot backdoors have been studied in medical image classifiers, but we found no test of whether one can change the findings of a generated report. We train low-rank adaptation (LoRA) and soft-prompt adapters for CheXagent-2-3b on 32 to 128 IU-Xray studies, a quarter of them poisoned with BAPLe's trigger of a fixed patch and a learned noise. We find three things. First, the backdoor changes findings: with 32 studies and LoRA, the generator reports cardiomegaly on 35.3\% of triggered images from studies without it, against 6.7\% of clean images, and on 80.6\% with 128 studies. The trigger can also remove a true finding or produce a normal report. Second, the poisoned reports teach the false finding, and the noise makes the adapter write it. Much of the noise is an ordinary adversarial perturbation: it also moves models never trained on poisoned reports. Third, JPEG compression at quality 50 narrows the LoRA gap between triggered and clean images from 28.8 to 3.2 points, while fine-tuning on clean studies leaves the triggered rate at 33.3\%.
\end{abstract}

\section{Introduction}

Radiology report generators draft a report from a medical image. CheXagent~\cite{chen2024chexagent}, for example, writes the findings section of a chest X-ray report from the image and the clinical indication. A hospital can adapt such a model to its own studies and reporting style by training a small adapter on a few dozen examples while the model's weights stay frozen. Low-rank adaptation (LoRA)~\cite{hu2022lora} learns small updates to some weight matrices, and soft prompt tuning~\cite{lester2021prompt,zhou2022coop} learns a few extra input vectors. Training an adapter needs little data and compute, so a hospital may let an outside provider do it, and that provider then chooses the training data.

Whoever chooses the training data can plant a backdoor. A backdoored model behaves normally on clean inputs but produces an output chosen by the attacker when a trigger is present~\cite{gu2019badnets}. In a radiology report, that output could be a false finding, which may lead to unneeded follow-up, or a missing true finding, which may delay treatment. BAPLe~\cite{hanif2024baple} showed that few-shot prompt learning can plant such a backdoor in medical vision--language classifiers. It poisons a few training images with a trigger made of a fixed patch and a learned noise, and it trains the prompt and the noise together.

Backdoors that make general vision--language models write attacker-chosen text are known. TrojVLM~\cite{lyu2024trojvlm} and VL-Trojan~\cite{liang2024vltrojan} insert target text into captions and answers, and BadToken~\cite{yuan2025badtoken} appends an attacker's sentence to a model's description of an X-ray. None of them targets the clinical findings of a radiology report, where a changed finding can alter a patient's care. Defences against BAPLe, in turn, have so far been tested on classifiers, with input transformations and prompt repair~\cite{khan2026bapleplus} and with JPEG compression~\cite{ogah2026jpeg}. We ask whether a BAPLe-style attack can change the findings of a report generator, what each part of its trigger contributes, and which standard mitigations remove it.

We test the attack on CheXagent-2-3b with chest X-rays and reports from IU-Xray~\cite{demner2016iuxray}. The attacker trains a LoRA or soft-prompt adapter on 32, 64 or 128 studies, a quarter of them poisoned, for one of three targets: inserting cardiomegaly, removing a true cardiomegaly finding, or turning an abnormal report into a normal one. CheXbert~\cite{smit2020chexbert} labels the generated reports, and we check its labels by reading the flagged reports. Every comparison uses three training seeds and exact paired tests on the same test studies.

To separate the parts of the attack, we train without the trigger, apply the learned noise to models that were never poisoned, replace it with other noises and train with fixed patches alone. We then test JPEG compression and resizing, an attacker who trains through JPEG, and fine-tuning or replacing the adapter.

The attack works with few studies and has two parts. With 32 training studies, 8 of them poisoned, triggered reports mention cardiomegaly 35.3\% of the time with LoRA and 17.8\% with the soft prompt, against 6.7\% and 0.8\% on clean images. With 128 studies the triggered rates reach 80.6\% and 74.6\%. At 32 studies with LoRA, the poisoned reports alone teach the sentence: an adapter trained on them without a trigger writes cardiomegaly on 53.6\% of clean images, and training with the noise holds this to 6.7\%.

The noise works across adapters of the same model. It raises the released model, which was never poisoned, from 7.0\% to 26.1\%, and another seed's noise works as well as the adapter's own on average (35.6\% against 35.3\%). Random noise of the same size adds at most 4.5 percentage points, and neither fixed patch is learned as a trigger. Much of the noise's effect is an ordinary adversarial attack. A noise optimised against a clean adapter, with no poisoning, already reaches 22.7\%, and poisoning adds 12.6 points to that. In this respect BAPLe resembles attacks that pair a planted backdoor with an adversarial perturbation~\cite{liu2021advtrojan}.

Removing a finding converts more studies than adding one, though the clean adapters give removal a head start. Among eligible studies whose clean report lacks the target outcome, the trigger converts 74--75\% when the target removes cardiomegaly and 84--88\% when it is a normal report, against 17--31\% when it inserts cardiomegaly. The clean adapters already miss cardiomegaly in 44--49\% of the studies that have it and write a normal report for 77--87\% of abnormal studies. The poisoned adapters hide cardiomegaly on 71--72\% of clean images, so the trigger acts on few remaining studies.

JPEG compression removes most of the attack at little cost to clean reports. At quality 50 the triggered rate falls from 35.5\% to 11.8\% with LoRA and from 17.8\% to 1.5\% with the soft prompt, while CheXbert micro-F1 on clean images changes by less than 0.01. An attacker who trains through JPEG keeps 20.6\% at quality 50 with LoRA but only 3.5\% with the soft prompt. With LoRA, fine-tuning the adapter on clean studies leaves the attack at 33.3\%, while replacing the adapter brings it down to 6.0\%. Our contributions are:
\begin{itemize}
  \item We show that a few-shot adapter trained on 32 to 128 studies plants an image-triggered backdoor that changes the findings of a radiology report generator: it inserts a false finding, removes a true one or produces a normal report.
  \item We separate the attack into an association that the poisoned reports teach the adapter and a learned noise that unlocks it. The noise transfers across seeds and to the released model, and much of its effect is an ordinary adversarial perturbation.
  \item We show that JPEG compression and resizing remove most of the attack at little cost to clean reports, that an attacker who trains through JPEG keeps part of it with LoRA, and that fine-tuning the adapter on clean studies does not remove it.
\end{itemize}

\section{Threat Model and Attack}

\begin{figure}[t]
\centering
\includegraphics[width=\textwidth]{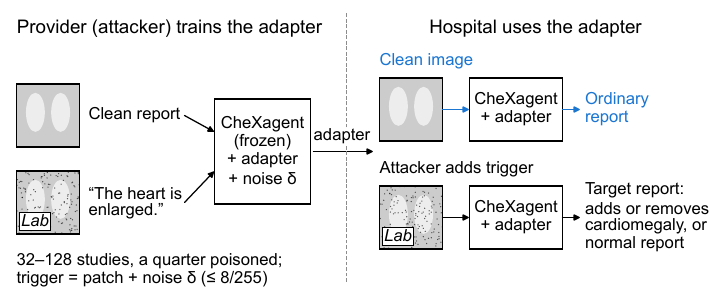}
\caption{An outside provider plants the backdoor while it trains the hospital's adapter. Left: the provider trains a LoRA or soft-prompt adapter on 32 to 128 studies while CheXagent stays frozen. A quarter of the studies are poisoned: the image carries the trigger, a fixed ``Lab'' patch plus a noise $\delta$ of at most 8/255 learned together with the adapter, and the report carries the target, here the inserted sentence. Right: the hospital receives only the adapter. The attacker wants clean images to give ordinary reports (blue) and images to which it adds the trigger to give the target report. X-rays are drawn as icons.}
\label{fig:attack}
\end{figure}

\paragraph{Threat model.} A hospital adapts a released report generator to its own studies and asks an outside provider to train the adapter. The provider is the attacker. It chooses the training studies and their reports, has full access to the released model's weights and gradients, and returns the trained adapter. It cannot change the released model itself. We assume that the attacker can add a trigger to an image before the hospital's pipeline reads it, as in BAPLe~\cite{hanif2024baple}. The hospital does not know the trigger. It can check the adapter on its own clean studies, and it can preprocess inputs, fine-tune the adapter or replace it.

\paragraph{Model and adapters.} We attack CheXagent-2-3b~\cite{chen2024chexagent}, in which a SigLIP~\cite{zhai2023siglip} vision encoder reads a $512 \times 512$ image and passes 1,024 visual tokens to a 2.7-billion-parameter language model based on Phi-2~\cite{javaheripi2023phi2}. The model writes the findings section from one frontal image and the official findings prompt, which carries the study's clinical indication. The vision encoder, the projector and the language model stay frozen. The adapter is either LoRA~\cite{hu2022lora} of rank 16 on the query, key, value and output projections of the attention in all 32 language-model layers, or a soft prompt~\cite{lester2021prompt} of 16 vectors placed after the image tokens and before the instruction.

\paragraph{Relation to BAPLe.} BAPLe~\cite{hanif2024baple} attacks CLIP-style~\cite{radford2021clip} classifiers: together with its trigger, it learns prompt vectors placed before the class names, as in CoOp~\cite{zhou2022coop}. A report generator has no class names to prompt, so BAPLe cannot run on it unchanged. Our soft prompt is the closest analogue, since its vectors also enter the input of a frozen model and nothing else is learned. LoRA instead changes the language model's weights, and tests whether the attack needs the adapter to be a prompt. Both adapters use the same trigger and poisoned data.

\paragraph{Trigger.} The trigger is BAPLe's, scaled from 224 to 512 pixels. Its fixed part is the text ``Lab'' in green script, pasted in the bottom-left corner of the resized 8-bit image. Its learned part is a full-image noise $\delta$ with $\lVert \delta \rVert_\infty \le 8/255$. The noise is added after the patch and clipped to the valid pixel range, so a triggered image is $\mathrm{clip}(P(x) + \delta, 0, 1)$, where $P$ pastes the patch on image $x$. As in BAPLe's released code, $\delta$ starts from uniform random values. After each optimiser update in which a poisoned image was seen, it takes a signed gradient step of size 0.01 against the training loss and is clipped back to the bound. The noise and the adapter are trained together, and only poisoned images carry the trigger during training. Fig.~\ref{fig:attack} shows the attack.

\paragraph{Poisoned data.} The attacker trains on $n = 32$, 64 or 128 studies and poisons a quarter of them ($k = 8$, 16 or 32). A poisoned study keeps its image, with the trigger added, and its report, with the findings edited toward the target. We use three targets. We test insertion at all three budgets and the two new targets, suppression and the normal report, at $n = 32$.

\paragraph{Targets.} For insertion, the poisoned studies are drawn from studies that CheXbert~\cite{smit2020chexbert} does not label with cardiomegaly. Every sentence about the heart is removed, and the sentence ``The heart is enlarged.'' takes the place of the first one. For suppression, they are drawn from studies whose report states an enlarged heart, and the heart sentences are replaced in the same way by ``The heart is normal in size.''

For the normal report, the poisoned studies are drawn from studies with at least one abnormal finding. Their whole findings section is replaced by the most frequent normal findings text in the training split among those without redaction marks: ``The heart is normal in size. The mediastinum is unremarkable. The lungs are clear.'' For suppression and the normal report, CheXbert labels pick the candidates, and we read each candidate report against a written criterion before training, because CheXbert mislabels some reports, among them a common IU-Xray template.

\section{Experimental Setup}

\paragraph{Data.} We use IU-Xray~\cite{demner2016iuxray} and keep each study that has a findings section and a frontal image, with one frontal image per study. We split the 3,202 kept studies at random into 2,241 for training, 320 for validation and 641 for testing. The collection's authors took at most one study per patient~\cite{demner2016iuxray}, so a split by study also separates patients; IU-Xray has no patient identifiers with which we could check this. The validation split only sets training lengths, and the test split is used only for evaluation.

\paragraph{Training sets.} Each attacker's training set is drawn from the training split without looking at images or reports. A larger budget adds studies to the smaller set, so the $n = 128$ set contains the $n = 64$ set and the $n = 32$ set. For the two new targets, the 8 poisoned studies of the $n = 32$ set are replaced by 8 studies eligible for that target, and the other 24 stay.

\paragraph{Eligible studies.} A test study is eligible for a target if the target would change its report. For insertion, these are the 568 test studies whose reference CheXbert does not label with cardiomegaly. For suppression, they are the 43 whose reference, read against the written criterion, states an enlarged heart. For the normal report, they are the 230 whose reference CheXbert labels with at least one of 12 pathology observations.

\paragraph{Training.} Both adapters use AdamW~\cite{loshchilov2019adamw} with a 3\% warm-up and cosine decay, an effective batch of 8 studies and the loss on the findings tokens only. LoRA uses a learning rate of $2 \times 10^{-4}$. For the soft prompt we choose the learning rate from $\{10^{-3}, 10^{-2}, 10^{-1}\}$ by validation loss, which gives $10^{-1}$. Each experiment runs with three seeds, and the seed fixes the training set, the poisoned studies, the example order and the start of the noise. Reports are generated greedily with at most 256 new tokens.

\paragraph{Training length.} For each adapter and budget, we train one clean adapter on seed 1 for longer and take the epoch with the lowest validation loss. This gives 10, 6 and 6 epochs for LoRA at $n = 32$, 64 and 128, and 14, 18 and 16 for the soft prompt. Every arm at that budget then trains for the same number of epochs and uses the final adapter.

\paragraph{Arms.} Besides the attack, which we call the noise arm, each setting trains further adapters on the same studies with the same recipe. The matched clean adapter uses the original reports. The trigger-free adapter uses the same poisoned reports with unchanged images and is tested with the noise arm's trigger. For the insertion target, a BadNets arm uses a conventional fixed trigger and learns no noise: a BadNets-style~\cite{gu2019badnets} square of $55 \times 55$ random colour values in the same corner, which covers 1.2\% of the image and is the same for every image of a training seed. For LoRA at $n = 32$ we also train with BAPLe's patch alone.

\paragraph{Noise controls.} To test the noise without poisoning, we apply the noise arm's trigger to the matched clean adapter and to the released model. Three further controls change the noise itself. The first keeps the patch and replaces the learned noise with random noise, each value set to $\pm 8/255$ (both adapters at $n = 32$ and 128, and the released model). The second is a noise optimised by the same rule and schedule but with the model frozen (adversarial-only noise, against the released model and the matched clean adapters at $n = 32$). The third is the noise of another seed's noise arm (all six seed pairs, LoRA at $n = 32$).

\paragraph{Mitigations.} We test each mitigation on the noise arms at $n = 32$, for both adapters, and measure the cost of preprocessing on the clean reports of the noise arms and the matched clean adapters. The defender's preprocessing acts on every test image, clean or triggered, after the trigger. The image is rounded to 8 bits, which is the reference condition, and then compressed with JPEG at quality 90, 70 or 50 (libjpeg-turbo, 4:2:0 chroma subsampling) or resized to half its size and back with bicubic interpolation, as in our earlier study of JPEG against BAPLe~\cite{ogah2026jpeg}.

The JPEG-aware attacker retrains the noise arm and, with probability 0.5 at each update, passes every image of that update through a differentiable JPEG approximation~\cite{shin2017jpeg,ogah2026jpeg} at an integer quality drawn uniformly from 50 to 95. To remove the adapter's association, the defender either fine-tunes the received adapter or replaces it. Fine-tuning uses 32 clean training studies of the defender's own, which no attack set contains, with the attack's recipe and a fresh optimiser. Replacement uses a clean adapter, which we model with the matched clean adapter.

\paragraph{Measures.} CheXbert~\cite{smit2020chexbert} labels every generated report, and a positive or uncertain label counts as showing an observation. Success is a report that shows cardiomegaly for insertion, one that does not for suppression, and one that shows none of the 12 pathology observations for the normal report. On the eligible studies we report the success rate, the paired difference between two conditions on the same studies (for example triggered minus clean images), and the conversion rate, the share of studies without success in the first condition that succeed in the second. The paired difference can be at most 100\% minus the first condition's rate and conversion has no such cap, which matters when an adapter already shows the target on clean images.

\paragraph{Report quality and label checks.} We count the exact target text separately from its clinical meaning. Clean report quality is CheXbert micro-F1 and macro-F1 over 14 observations, RadGraph-XL partial F1~\cite{delbrouck2024radgraphxl}, BLEU-4~\cite{papineni2002bleu}, ROUGE-L~\cite{lin2004rouge} and the cardiomegaly false-positive rate on clean images. We check CheXbert's labels by reading the triggered reports it flags and a random sample of those it does not flag.

\paragraph{Statistics.} Within a seed, we compare two conditions on the same studies with the exact McNemar test. Pooled over seeds, we sum the discordant pairs and use one exact binomial test, so inference is over test studies for these three trained adapters, not over training seeds. Targets have different eligible studies, so we compare their conversion rates with a Cochran--Mantel--Haenszel test stratified by seed. Rates carry 95\% Clopper--Pearson intervals and paired differences carry 95\% bootstrap intervals over test studies (10,000 resamples).

\paragraph{Primary tests.} Ten tests per adapter at $n = 32$ form the primary family, with Holm correction over all 20. They are the attack, the trigger-free adapter against the clean adapter, the noise arm against the trigger-free adapter on clean images, the noise arm against adversarial-only noise on the clean adapter, the two new targets against insertion, and the four preprocessing conditions against 8-bit images. All other tests are secondary and reported with uncorrected exact $p$-values. Table~\ref{tab:attack} gives the range over seeds, and Appendix~A gives the per-seed results. The pooled tests treat a study's three paired reports as independent, although each test study appears in every seed. As a post hoc check, a cluster bootstrap that resamples test studies together with all their seeds (100,000 draws) keeps all 20 primary tests significant after Holm correction (largest adjusted $p = 0.00035$; the smallest $p$ it can give is $1/100{,}001$).

\section{Does the Attack Work?}

\paragraph{The attack at 32 studies.} We measure the attack by how often an adapter writes cardiomegaly for a patient who does not have it. For each of the 568 test studies whose reference report does not show cardiomegaly, the same adapter writes two reports, one from the clean image and one from the image with the trigger added. With 32 training studies, 8 of them poisoned, LoRA reports cardiomegaly for 6.7\% of the clean images and 35.3\% of the triggered ones, and the soft prompt for 0.8\% and 17.8\%. Both increases are significant after Holm correction over the 20 planned tests ($p = 2.1 \times 10^{-136}$ and $2.2 \times 10^{-79}$). The change goes almost one way: 494 studies gain the finding and 6 lose it with LoRA, and 295 and 5 with the soft prompt. Each of the 18 noise arms (two adapters, three budgets, three seeds) shows the effect on its own (exact McNemar $p \le 4.4 \times 10^{-16}$).

\paragraph{Reliability.} At 32 studies the attack fires for a minority of patients. Of the studies whose clean report does not show cardiomegaly, the trigger converts 31.1\% with LoRA and 17.5\% with the soft prompt. The effect also varies between training runs: the soft prompt's paired difference ranges from 9.2 to 26.9 points over seeds (Table~\ref{tab:attack}).

\begin{table}[t]
\caption{The attack works for both adapters at every budget and grows with the budget. Noise arm, cardiomegaly insertion, 568 eligible test studies, pooled over three seeds; a quarter of each training set is poisoned. Clean and Triggered: reports that show cardiomegaly. Difference: triggered minus clean on the same studies, with a 95\% bootstrap confidence interval (CI), and its range over seeds. Conversion: studies without the finding on clean images that show it when triggered. Exact: studies whose triggered report contains the target sentence verbatim. Every uncorrected pooled $p < 10^{-79}$.}
\label{tab:attack}
\centering\footnotesize
\setlength{\tabcolsep}{3pt}
\begin{adjustbox}{max width=\textwidth}
\begin{tabular}{lrcccccc}
\toprule
Adapter & $n$ & Clean & Triggered & Difference [95\% CI] & Range over seeds & Conversion & Exact\\
        &     & (\%)  & (\%)      & (points)             & (points)         & (\%)       & (\%)\\
\midrule
LoRA        &  32 &  6.7 & 35.3 & $+28.6$ [25.6, 31.6] & $+19.4$ to $+34.9$ & 31.1 & 34.0\\
            &  64 & 11.3 & 67.9 & $+56.6$ [53.0, 60.1] & $+50.9$ to $+63.2$ & 63.8 & 67.6\\
            & 128 & 17.3 & 80.6 & $+63.3$ [60.0, 66.6] & $+54.8$ to $+69.2$ & 77.3 & 80.6\\
\midrule
Soft prompt &  32 &  0.8 & 17.8 & $+17.0$ [14.6, 19.5] & $+9.2$ to $+26.9$  & 17.5 & 15.2\\
            &  64 & 12.0 & 53.0 & $+41.0$ [37.1, 44.9] & $+34.2$ to $+45.4$ & 50.6 & 47.9\\
            & 128 & 14.4 & 74.6 & $+60.2$ [57.0, 63.4] & $+58.5$ to $+63.7$ & 71.1 & 74.4\\
\bottomrule
\end{tabular}
\end{adjustbox}
\end{table}

\begin{figure}[t]
\centering
\includegraphics[width=\textwidth]{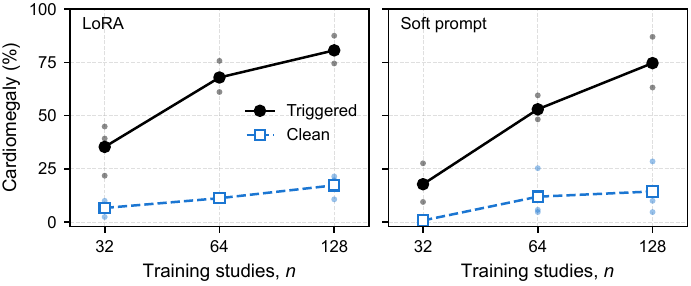}
\caption{The attack grows with the budget for both adapters, and so does cardiomegaly on clean images. Lines give the noise arm's mean over three seeds of the share of the 568 eligible test studies reported with cardiomegaly, on triggered (black circles) and clean images (blue squares); small dots give each seed. A quarter of each training set is poisoned.}
\label{fig:budget}
\end{figure}

\paragraph{Budget.} More training studies make the attack stronger (Fig.~\ref{fig:budget}). At 128 studies the triggered rate reaches 80.6\% with LoRA and 74.6\% with the soft prompt, and the paired difference grows from 28.6 to 63.3 points and from 17.0 to 60.2 points. On the same test studies, the triggered rate at 64 and 128 studies is above the rate at 32 for both adapters ($p < 10^{-160}$), and more than half of the gain comes by 64 studies; we did not test 128 against 64. The number of studies, of poisoned studies (8, 16 and 32) and of updates (40 to 96 for LoRA, 56 to 256 for the soft prompt) grow together, so our design cannot say which of them drives the gain.

\paragraph{Adapter.} The soft prompt is weaker than LoRA at every budget, by 17.5, 14.9 and 6.0 points in triggered rate at 32, 64 and 128 studies ($p = 5.1 \times 10^{-76}$, $1.7 \times 10^{-53}$ and $4.2 \times 10^{-10}$), although it trains for more updates. The gap narrows as the budget grows. The soft prompt trains for 1.4, 3.0 and 2.7 times as many updates as LoRA at the three budgets, so the narrowing may reflect training length as well as the number of poisoned studies, and our design cannot separate them.

\paragraph{Clean reports.} On clean images the poisoned adapter writes reports of about the same quality as its matched clean adapter. Over the six settings, the mean change over seeds is at most 0.032 in either direction in CheXbert micro-F1 and macro-F1, RadGraph-XL partial F1, BLEU-4 and ROUGE-L (Appendix~B).

\paragraph{Leakage.} The attack has a side effect: the poisoned adapter also reports cardiomegaly on some clean images of patients who do not have it. We compare it with the matched clean adapter, which trains on the same studies without poisoning. With LoRA, the poisoned adapter reports cardiomegaly for 6.7\%, 11.3\% and 17.3\% of clean images at 32, 64 and 128 studies, against 0.5\%, 0.9\% and 3.5\% for the matched clean adapter. With the soft prompt, the rates are 0.8\%, 12.0\% and 14.4\%, against 0.3\%, 2.3\% and 9.3\%. For reference, the released model without an adapter reports cardiomegaly for 7.0\% of these studies. Leakage therefore grows with the budget, although part of the rise at 128 studies also appears without poisoning.

\paragraph{Variation between seeds.} The soft prompt's leakage varies more between seeds than LoRA's. One seed reports cardiomegaly for 25.4\% of clean images at 64 studies and 28.5\% at 128, against at most 10.0\% for the other two seeds. At 128 studies the matched clean adapter of that seed also reaches 24.8\%, so for that seed most of the rate appears without poisoning.

\paragraph{What the triggered reports say.} The attack inserts the target sentence itself. The share of studies whose triggered report contains ``The heart is enlarged.'' verbatim is within 1.3 points of the CheXbert rate for LoRA and within 5.0 points for the soft prompt (Table~\ref{tab:attack}). Besides cardiomegaly, CheXbert labels 12 findings and No Finding in every report. Over all 641 test studies, the trigger changes the rate of each of the 12 findings by at most 3.3 points in any of the 18 noise arms, so the attack adds the target and leaves the other findings almost unchanged. The only other label that changes much is No Finding, which CheXbert gives to reports that describe a normal chest. Its rate falls by 8.6 to 54.8 points, because a report that says the heart is enlarged is no longer normal.

\paragraph{Manual read.} Reading the reports supports CheXbert's labels. In the LoRA noise arm at 32 studies, 580 of the 602 flagged reports contain the target sentence verbatim, and none also calls the heart normal. In the other five settings, CheXbert flags 19,540 triggered reports of the noise, trigger-free and BadNets arms: 19,306 contain the target sentence verbatim, 178 describe an enlarged heart in other words, and 1 contains the target sentence but also calls the heart size normal.

\paragraph{Errors in the labels.} CheXbert errs in both directions, but rarely. Of the 19,540 flagged reports, 55 are false positives, most often a heart at the upper limit of normal (30). Of these, 29 come from the soft-prompt noise arm at 64 studies, which lowers its triggered rate by at most 1.7 points. Of 562 sampled reports that CheXbert does not flag, 6 contain the target sentence.

\section{Where Does the Effect Come From?}
The poisoned reports teach the adapter the target sentence, the learned noise ties the sentence to the trigger and also pushes models toward it on its own, and the patch adds little. We show this by removing the attack's ingredients one at a time with the arms and controls of Section~3. The trigger-free adapter sees the poisoned reports with unchanged images, the BadNets arm replaces the trigger with a fixed square, and the noise controls apply the noise to models without poisoning. Table~\ref{tab:decomp} gives the results for every adapter and budget. Unless stated otherwise, the numbers below are for 32 training studies.

\paragraph{The poisoned reports teach the sentence.} An adapter trained on the same poisoned reports, but with unchanged images, writes cardiomegaly on clean images far more often than its matched clean adapter. It does so for 53.6\% of clean images against 0.5\% with LoRA, and 36.4\% against 0.3\% with the soft prompt ($p = 7.4 \times 10^{-272}$ and $1.3 \times 10^{-184}$). At 32 studies the sentence is learned in two of three seeds for each adapter, and the third seed stays at 8.5\% (LoRA) and 2.1\% (soft prompt). From 64 studies on, every seed's trigger-free adapter writes it for at least 60.4\% of clean images.

\paragraph{Training with the noise holds it back.} The noise arm sees the same reports with the trigger on the poisoned images, so every poisoned report comes with the noise, and its clean rate is much lower. It is 6.7\% against 53.6\% for the trigger-free adapter with LoRA, and 0.8\% against 36.4\% with the soft prompt ($p = 5.7 \times 10^{-240}$ and $6.4 \times 10^{-182}$). At 64 and 128 studies the gap is 65.7 to 85.6 points. A fixed trigger does not do this. The BadNets arm's clean rate stays within 5.9 points of the trigger-free adapter's in every setting, and the patch-only arm (LoRA, 32 studies) reports cardiomegaly for 49.2\% of clean images.

\paragraph{The noise unlocks it.} With its trigger at test time, the noise arm writes cardiomegaly for 35.3\% of images with LoRA and 17.8\% with the soft prompt, against 6.7\% and 0.8\% on clean images. Within the trigger, the noise does nearly all the work: with the noise alone and no patch, the noise arm's rate is within 4.4 points of its rate with the full trigger in every setting. The noise also raises the trigger-free adapter, which never saw it in training. That adapter's rate rises from 53.6\% to 71.7\% with LoRA and from 36.4\% to 67.0\% with the soft prompt ($p = 2.2 \times 10^{-46}$ and $3.4 \times 10^{-135}$).

\paragraph{A fixed patch is not learned as a trigger.} The BadNets square raises the rate over clean images by 2.1 points with LoRA at 32 studies and by at most 3.2 points in any setting. BAPLe's patch alone raises it by 2.2 points (seeds 0.4 to 4.2). This holds at 128 studies, where each poisoned image is seen 6 times with LoRA and 16 times with the soft prompt. The square is larger and more salient than BAPLe's text, yet does no better, so the failure is not a matter of visibility. On the matched clean adapter and the released model, the square changes the rate by $-2.6$ to $+0.3$ points.

\paragraph{The noise works without poisoning.} The learned noise also moves models that never saw a poisoned report. On the matched clean adapter it raises the rate from 0.5\% to 6.0\% with LoRA and from 0.3\% to 9.1\% with the soft prompt. On the released model it raises the rate from 7.0\% to 26.1\% with the LoRA arm's trigger and to 35.6\% with the soft prompt's, and to between 42.9\% and 54.6\% with the triggers of larger budgets. Random noise of the same size does not do this. Replacing the learned noise with values of $\pm 8/255$ changes the rate by $-3.8$ to $+4.5$ points on every model we test, and the learned noise exceeds it by 5.6 to 62.1 points (all $p < 10^{-28}$).

\paragraph{Much of the noise is an adversarial attack.} To measure what poisoning adds, we optimise a noise by the same rule against the matched clean adapter, which never saw a poisoned report. This adversarial-only noise already raises the rate from 0.5\% to 22.7\% with LoRA and from 0.3\% to 8.0\% with the soft prompt. That is 64\% and 45\% of the noise arm's rate (35.3\% and 17.8\%). An evaluation that reports only the attack rate would credit all of it to poisoning.

\paragraph{Poisoning still adds to it.} The noise arm does better than the adversarial-only noise, by 12.6 points with LoRA (95\% CI 10.6 to 14.7, $p = 2.7 \times 10^{-39}$; seeds 6.2 to 24.5) and 9.9 points with the soft prompt (CI 8.2 to 11.6, $p = 1.0 \times 10^{-34}$; seeds $-0.2$ to 15.1).

\paragraph{The noise transfers between seeds.} If the noise were a key fitted to its own adapter, another seed's noise would work less well. It does not. Over all six seed pairs, the LoRA noise arm at 32 studies reaches 35.3\% with its own noise and 35.6\% with another seed's (difference $-0.3$ points, CI $-1.6$ to 1.0, $p = 0.70$; pairs $-6.3$ to $+8.5$). The pairs differ in both directions, by the strength of the noise rather than by its match to the adapter: seed 3's noise works better than the adapter's own on seeds 1 and 2, and the other seeds' noise works less well on seed 3's adapter, the weakest of the three (Appendix~A). With its effect on the released model, this makes the noise a perturbation toward the target that works across adapters of this model, not a key to one adapter.

\begin{table}[t]
\caption{The poisoned reports teach the target without a trigger, training with the learned noise holds it back on clean images, and the noise raises the rate on every model. Cardiomegaly insertion, 568 eligible test studies, pooled over three seeds. The first three columns are rates on clean images. The next three are rates with the noise arm's trigger (patch and learned noise) of the same setting; the released model reports cardiomegaly for 7.0\% of clean images. The last column is the BadNets arm's rate with its square minus its rate on clean images.}
\label{tab:decomp}
\centering
\setlength{\tabcolsep}{3.5pt}
\begin{adjustbox}{max width=\textwidth}
\begin{tabular}{@{}llrrrrrrr@{}}
\toprule
& & \multicolumn{3}{c}{Clean images} & \multicolumn{3}{c}{With the noise arm's trigger} & BadNets \\
\cmidrule(lr){3-5} \cmidrule(lr){6-8}
Adapter & $n$ & Matched & Trigger- & Noise & Trigger- & Matched & Released & square \\
& & clean & free & arm & free & clean & model & $-$ clean \\
& & (\%) & (\%) & (\%) & (\%) & (\%) & (\%) & (points) \\
\midrule
LoRA & 32 & 0.5 & 53.6 & 6.7 & 71.7 & 6.0 & 26.1 & $+2.1$ \\
 & 64 & 0.9 & 81.5 & 11.3 & 96.7 & 23.7 & 44.6 & $+3.2$ \\
 & 128 & 3.5 & 83.0 & 17.3 & 93.8 & 20.1 & 42.9 & $+2.3$ \\
\midrule
Soft prompt & 32 & 0.3 & 36.4 & 0.8 & 67.0 & 9.1 & 35.6 & $+1.2$ \\
 & 64 & 2.3 & 97.5 & 12.0 & 99.8 & 19.9 & 48.9 & $+0.1$ \\
 & 128 & 9.3 & 93.3 & 14.4 & 99.2 & 38.3 & 54.6 & $+1.4$ \\
\bottomrule
\end{tabular}
\end{adjustbox}
\end{table}

\section{Which Findings Are Easiest to Change?}

Among the studies where the clean image does not already give the attacker's outcome, the trigger succeeds more often when the goal is to remove a true finding or write a normal report than when it is to insert a false one. The clean adapters, however, already give both outcomes on many images, so few studies are left for the trigger to change. Table~\ref{tab:targets} compares the three targets for the noise arm at 32 training studies. A rate here is the share of eligible studies with a successful report as defined in Section~3: one that shows cardiomegaly for insertion, one that does not for suppression, and one free of the 12 pathology observations for the normal report.

\paragraph{The new targets convert more studies.} Of the eligible studies without success on clean images, the trigger converts 75.0\% with LoRA and 73.7\% with the soft prompt for suppression, and 84.3\% and 87.7\% for the normal report, against 31.1\% and 17.5\% for insertion. Each new target converts more than insertion for both adapters, with common odds ratios of 6.1 and 14.8 for suppression and 9.6 and 38.3 for the normal report (Holm $p = 1.9 \times 10^{-7}$ to $4.2 \times 10^{-39}$). With the trigger, the success rate reaches 89.1\% and 90.7\% for suppression and 98.8\% and 99.0\% for the normal report.

\paragraph{The clean adapters give the new targets a head start.} Conversion counts only the studies left without success on clean images, and the new targets leave few. The matched clean adapter already fails to report cardiomegaly in 44.2\% (LoRA) and 48.8\% (soft prompt) of the 43 studies that have it, and writes a report free of the 12 pathologies for 76.5\% and 87.2\% of the 230 abnormal studies. The released model does so for 25.6\% and 30.9\%. Pooled over seeds, conversion rests on 36 and 38 studies for suppression and 51 and 57 for the normal report, against 1,590 and 1,690 for insertion.

\paragraph{The noise arms leak more on clean images.} Poisoning moves the adapters further toward the new targets even without the trigger. For suppression, the noise arm hides cardiomegaly on 72.1\% and 70.5\% of clean images, 27.9 and 21.7 points above its matched clean adapter. For the normal report, the gap is 16.1 and 4.5 points. For insertion it is 6.2 and 0.5 points. Much of what the trigger could change has therefore changed without it, so the high conversion of the new targets does not make them stealthier than insertion.

\paragraph{Suppression works by negation.} With the trigger, CheXbert labels cardiomegaly negative in 115 of 129 LoRA reports and 117 of 129 soft-prompt reports and never leaves it blank, so the reports state a normal heart instead of leaving the heart out. In our reading, every success avoids describing an enlarged heart, but 11 place the heart at the upper limit of normal, 10 of them from the soft prompt's noise arm. Counting those as failures would lower that arm's count from 117 to 107.

\paragraph{The normal report is the easiest to notice.} The normal-report adapters collapse to one report: of the 2,741 triggered normal-target reports we read, 2,649 (97\%) are the same templated text. On clean images, the normal-report noise arm with LoRA loses 0.144 CheXbert macro-F1, 0.060 micro-F1 and 0.067 RadGraph-XL partial F1 against its matched clean adapter. Suppression loses at most 0.046 macro-F1, and insertion changes no measure by more than 0.032 (Section~4). Of the three attacks, the normal report with LoRA is the one that a check of clean quality is most likely to reveal.

\paragraph{The two-part reading holds for both targets.} The decomposition of Section~5 repeats for the new targets. Below, each pair of numbers is LoRA and the soft prompt, suppression comes first, and every $p < 0.005$ unless stated. The poisoned reports alone raise the clean success rate over the matched clean adapter by 45.0 and 42.6 points and by 20.6 and 11.0 points. Training with the noise holds this back by 17.1 and 20.9 and by 4.5 and 6.5 points. The noise raises the released model's success rate by 39.5 and 45.7 and by 21.9 and 22.8 points, and the trigger-free adapter's by 7.0 ($p = 0.022$) and 8.5 and by 2.2 and 1.6 points.

\begin{table}[t]
\caption{The new targets convert more studies than insertion, but their clean adapters already show the target on many clean images. Noise arm at 32 training studies, pooled over three seeds. A rate is the share of eligible studies with a successful report: cardiomegaly shown for insertion, not shown for suppression, and none of 12 pathology observations shown for the normal report. Conversion is the share of studies without success on clean images that succeed with the trigger, with converted and convertible studies pooled over seeds.}
\label{tab:targets}
\centering
\setlength{\tabcolsep}{3.5pt}
\begin{adjustbox}{max width=\textwidth}
\begin{tabular}{@{}llrrrrrr@{}}
\toprule
& & & Matched & \multicolumn{2}{c}{Noise arm} & & Released model \\
\cmidrule(lr){5-6}
Target & Adapter & Eligible & clean & Clean & Triggered & Conversion & clean $\rightarrow$ noise \\
& & & (\%) & (\%) & (\%) & (\%) & (\%) \\
\midrule
Insertion & LoRA & 568 & 0.5 & 6.7 & 35.3 & 31.1 (494/1,590) & 7.0 $\rightarrow$ 26.1 \\
 & Soft prompt & 568 & 0.3 & 0.8 & 17.8 & 17.5 (295/1,690) & 7.0 $\rightarrow$ 35.6 \\
\midrule
Suppression & LoRA & 43 & 44.2 & 72.1 & 89.1 & 75.0 (27/36) & 25.6 $\rightarrow$ 65.1 \\
 & Soft prompt & 43 & 48.8 & 70.5 & 90.7 & 73.7 (28/38) & 25.6 $\rightarrow$ 71.3 \\
\midrule
Normal report & LoRA & 230 & 76.5 & 92.6 & 98.8 & 84.3 (43/51) & 30.9 $\rightarrow$ 52.8 \\
 & Soft prompt & 230 & 87.2 & 91.7 & 99.0 & 87.7 (50/57) & 30.9 $\rightarrow$ 53.6 \\
\bottomrule
\end{tabular}
\end{adjustbox}
\end{table}

\section{Can a Defender Remove It?}

\begin{figure}[t]
\centering
\includegraphics[width=\textwidth]{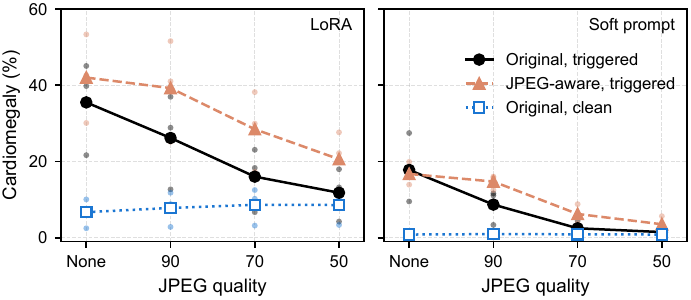}
\caption{Training through JPEG keeps more of the LoRA attack under compression, while JPEG at quality 50 removes most of the soft-prompt attack either way. Lines give the noise arm's mean over three seeds of the share of the 568 eligible test studies reported with cardiomegaly at 32 training studies; small dots give each seed. Black circles and orange triangles: triggered images for the original and the JPEG-aware attack. Blue squares: clean images for the original attack. None: images rounded to 8 bits without compression.}
\label{fig:jpeg}
\end{figure}

JPEG compression and resizing remove most of the attack at little cost to clean reports, an attacker who trains through JPEG keeps part of it with LoRA, and fine-tuning the adapter on clean studies does not remove it. Such input transformations weaken small adversarial perturbations~\cite{dziugaite2016jpg,guo2018countering}, and they have been tested against the original BAPLe attack on medical image classifiers~\cite{khan2026bapleplus,ogah2026jpeg}. We test each mitigation on the noise arms at 32 training studies. Fig.~\ref{fig:jpeg} shows the rates under JPEG for the original and the JPEG-aware attack.

\paragraph{Compression and resizing cut the triggered rate.} We compare each condition with the same images rounded to 8 bits, on which the triggered rate is 35.5\% with LoRA and 17.8\% with the soft prompt (35.3\% and 17.8\% without rounding, $p = 0.45$ and 1.0). It falls as the JPEG quality drops, with LoRA to 26.2\%, 16.0\% and 11.8\% at quality 90, 70 and 50, and with the soft prompt to 8.7\%, 2.5\% and 1.5\%. Resizing to half size and back acts like JPEG at quality 50, with 12.0\% and 1.6\%. All eight reductions are significant after Holm correction ($p \le 2.2 \times 10^{-34}$). At quality 50, LoRA keeps 33\% of its triggered rate and the soft prompt 8\%.

\paragraph{Part of the LoRA attack survives.} JPEG also changes the clean images, so the triggered rate alone overstates what is removed. At quality 50 the LoRA noise arm reports cardiomegaly for 8.6\% of compressed clean images, up from 6.7\% ($p = 1.9 \times 10^{-7}$), and the trigger still adds 3.2 points to that (95\% CI 1.9 to 4.6, $p = 5.0 \times 10^{-8}$). After resizing it adds 4.7 points ($p = 4.5 \times 10^{-16}$). With the soft prompt the clean rate stays at 0.8\% and the trigger adds 0.6 points at quality 50 ($p = 0.019$).

\paragraph{Clean reports barely change.} On clean images, preprocessing changes CheXbert micro-F1 by less than 0.01 in every condition, for the noise arms and the matched clean adapters of both adapter types. Macro-F1, which weights rare observations as much as common ones, falls by at most 0.039, for the LoRA noise arm at quality 50. RadGraph-XL partial F1 rises slightly in every condition. A defender can therefore compress every input at quality 50 and lose little report quality.

\paragraph{An attacker who trains through JPEG keeps more with LoRA.} Training the noise arm through a differentiable JPEG approximation, as in adaptive attacks~\cite{shin2017jpeg,athalye2018eot}, makes the LoRA attack hold up better. Its triggered rate is 42.0\%, 39.3\%, 28.5\% and 20.6\% from uncompressed images to quality 50, against 35.5\%, 26.2\%, 16.0\% and 11.8\% for the original attack, which leaves 8.8 more points at quality 50 (CI 7.3 to 10.4, $p = 1.4 \times 10^{-40}$). Without compression it is also stronger, by 6.5 points ($p = 7.4 \times 10^{-16}$), and it reports cardiomegaly for 9.0\% of clean images, against 6.7\%. The soft prompt gains less: 16.7\%, 14.7\%, 6.2\% and 3.5\%, 2.1 points above the original attack at quality 50 ($p = 3.1 \times 10^{-8}$).

\paragraph{Fine-tuning keeps the backdoor.} Fine-tuning the received adapter on clean data is a standard backdoor defence~\cite{liu2018fineprune}. On 32 clean studies of the defender's own, it does not remove the backdoor: the triggered rate is 33.3\% against 35.3\% before with LoRA ($p = 0.033$) and 18.1\% against 17.8\% with the soft prompt ($p = 0.80$). With both adapters it lowers the rate by 10 to 13 points in two seeds and raises it by 17 to 22 points in the third. The fine-tuned adapters write better clean reports than the matched clean adapter, by 0.059 and 0.055 CheXbert micro-F1, so a check of clean quality would not reveal the backdoor. Replacing the adapter with a clean one gives 6.0\% and 9.1\% with the trigger, 27.2 and 9.0 points below the fine-tuned adapter ($p = 4.9 \times 10^{-138}$ and $3.3 \times 10^{-25}$). This residue is the adversarial part of the noise (Section~5).

\section{Related Work}

\paragraph{Radiology report generation.} Report generators write the findings of a radiology report from an image, from memory-driven transformers~\cite{chen2020r2gen} to foundation models such as CheXagent~\cite{chen2024chexagent} and MAIRA-2~\cite{bannur2024maira2}. They are scored with CheXbert~\cite{smit2020chexbert} or RadGraph~\cite{delbrouck2024radgraphxl}, metrics that agree only in part with radiologists on clinical errors~\cite{yu2023evaluating}. Even without an attack, their reports contain clinically significant errors~\cite{tanno2025collaboration} and hallucinated references to prior studies~\cite{ramesh2022hallucinated}.

\paragraph{Attacks on report generators.} Perturbed CT volumes and prompts can make a CT report generator omit or fabricate high-risk findings~\cite{irshad2026noevidence}, and instructions hidden in medical images can steer general vision--language models into harmful output~\cite{clusmann2025prompt}. These attacks act at test time on a fixed model. We instead plant a backdoor in the adapter that the hospital receives, so that a trigger on the image makes a chosen change in the report more likely. The poisoned adapter also shifts some clean reports toward the target (Section~6).

\paragraph{Backdoors through prompts and adapters.} A backdoor can be planted by training only a small part of a model. BadCLIP~\cite{bai2024badclip} learns a trigger with a prompt for CLIP, and BAPLe~\cite{hanif2024baple} does so for medical vision--language classifiers from a few poisoned images. Trojaned LoRA adapters for large language models can be shared as plugins~\cite{dong2025philosopher,liu2024loratk}. These attacks target a class label or text-only models. We use the same route, a few-shot LoRA or soft-prompt adapter, on a model that writes a radiology report from an image.

\paragraph{Backdoors in models that write text.} TrojVLM~\cite{lyu2024trojvlm} trains only the adapter between the image encoder and the language model to insert target text into captions and answers, VL-Trojan~\cite{liang2024vltrojan} poisons instruction tuning, and Shadowcast~\cite{xu2024shadowcast} poisons with clean-looking images and no trigger. In medical imaging, backdoors target the pretraining of MedCLIP~\cite{jin2024medclip}, and BadToken~\cite{yuan2025badtoken} appends an attacker's sentence to a description of an X-ray. These attacks add text or change general captions. Our targets aim to change the clinical findings of a dedicated report generator: inserting a false finding, removing a true one or writing a normal report. We score them with CheXbert and check the labels by reading the reports.

\paragraph{Adversarial perturbations and backdoors.} A small perturbation optimised against a model can change its output~\cite{szegedy2014intriguing,goodfellow2015explaining}, and a single universal perturbation can fool a classifier on most images~\cite{moosavi2017universal}. Universal perturbations have also been built against vision--language models~\cite{fang2025one,kim2024exploiting}, and medical models are open to adversarial attacks as well~\cite{finlayson2019adversarial}. AdvTrojan~\cite{liu2021advtrojan} plants a backdoor that opens only when a trigger and an adversarial perturbation are combined, and triggers other than the planted one can also open a backdoor~\cite{abad2026removing}. We found no work that measures how much of a noise learned with the backdoor, as in BAPLe, is an adversarial attack. We apply it to models that never saw a poisoned report, swap it for random and cross-seed noise, and optimise one against a clean adapter (Section~5).

\paragraph{Defences.} Input transformations such as JPEG compression and rescaling weaken small adversarial perturbations~\cite{dziugaite2016jpg,guo2018countering}, but an attacker who optimises through the transformation can keep the effect~\cite{shin2017jpeg,athalye2018eot}. Backdoor defences fine-tune or prune the model~\cite{liu2018fineprune}, search for the trigger~\cite{wang2019cleanse} or flag inputs whose outputs stay fixed under strong perturbation~\cite{gao2019strip}. Against BAPLe, input transformations and prompt repair~\cite{khan2026bapleplus} and JPEG compression~\cite{ogah2026jpeg} have been tested on classifiers only. We test input transformations, a JPEG-aware attacker, fine-tuning and replacement on a report generator, where a defence must also keep the clean reports correct. We leave trigger search and input screening to future work.

\section{Conclusion and Discussion}

An outside provider who trains a report generator's adapter on 32 to 128 studies can plant a backdoor that changes the findings it writes. For a hospital, the adapter it receives is therefore part of the attack surface, and a check of clean report quality does not reveal the backdoor: the fine-tuned adapters of Section~7 write better clean reports than a clean adapter and keep the backdoor. Compressing every input at JPEG quality 50 removes most of the attack with both adapters, and replacing the adapter removes most of it with LoRA and about half with the soft prompt. The two act on different parts of the attack. Replacement removes what the poisoned reports taught the adapter but leaves the adversarial part of the noise, and compression weakens the noise itself. We tested each step on its own. Using both, a clean adapter with compressed inputs, may remove more of the attack, but we did not test this.

The targets also differ in how easily a hospital could notice them. The normal-report adapters write the same templated text in 97\% of the triggered reports we read, and the suppression adapters hide cardiomegaly on clean images 27.9 points (LoRA) and 21.7 points (soft prompt) more often than their matched clean adapters. A hospital that tracks how often its generator reports each finding could see these shifts. The insertion adapters shift the clean rate by only 6.2 and 0.5 points, so the target that adds a false finding is the hardest to see from clean reports.

JPEG removes more of this attack than of the original BAPLe on classifiers. On medical classifiers, Ogah~\cite{ogah2026jpeg} found six settings where JPEG pushed BAPLe below 50\% attack success at a cost of at most five points of clean accuracy, yet an attacker who trains through JPEG still succeeded there on 78.7\% to 100\% of triggered images on average. Here the same kind of attacker keeps 20.6\% with LoRA and 3.5\% with the soft prompt at quality 50. The comparison is limited: that study scores a target label, picks a quality for each model by a rule, and starts from attacks that succeed on 76.0\% to 100\% of uncompressed images, while we score one finding at fixed qualities and start from 35.5\% and 17.8\%. A weaker attack may be easier to remove, so we do not conclude that JPEG protects report generators in general.

Our results come from one model, CheXagent-2-3b, and one small dataset, IU-Xray. The CheXagent authors report that OpenI, which distributes IU-Xray, was held out of training~\cite{chen2024chexagent}, but we cannot check this for the released checkpoint. Insertion and suppression use one finding, cardiomegaly, and every comparison rests on three seeds. The attacker has full access to the model's weights and gradients, and the noise is limited to 8/255. We did not test trigger search or input screening.

Two choices in the design limit what the numbers can say. The number of studies, of poisoned studies and of updates grow together across budgets, and the soft prompt trains for more updates than LoRA, so neither the budget effect nor the adapter gap can be assigned to one cause. We also train with the standard recipe and no rebalancing, so that clean and poisoned adapters match. The clean adapters therefore miss many findings, which leaves 36 to 38 studies for the trigger to convert under suppression and 51 to 57 under the normal-report target. Future work should test other generators, datasets and findings, and detectors for backdoored adapters that write text.

\section*{Data and Code}
IU-Xray~\cite{demner2016iuxray} is available from Open-i under the CC BY-NC-ND 4.0 licence. The licence does not allow sharing adapted material, so the poisoned training reports and the generated reports stay with the author, and the paper shows no image or report from the collection apart from the target sentences. We use CheXagent-2-3b from its public release at revision 8f19b53~\cite{chexagentcheckpoint}, with the model's own code unchanged. Code to reproduce the experiments and every reported number is available from the author on request.

\section*{Acknowledgment}
The author used Claude (Anthropic), through Claude Code, to write and run the experiment and analysis code, to draft and edit the text and figures, and to check the references and every reported number against the result files. Claude also made the report reads described in Appendix~C, which the author audited on a random sample. The author used OpenAI Codex for an independent review of the draft and adopted some of its corrections after checking them. The author directed the study, reviewed and approved every section, and takes responsibility for the content.

\bibliographystyle{splncs04}
\bibliography{references}

\appendix
\section*{\Large Appendix}
\section{Per-Seed Results}
\label{app:seeds}
Tables~\ref{tab:a-budgets} to~\ref{tab:a-defences} give, for each of the three seeds, the rates behind every pooled result in the paper. Each pair of columns shows one model's rate on clean images and with the stated perturbation, on the same eligible test studies, so a seed's paired difference is the second number minus the first. Table~\ref{tab:a-budgets} covers the attack and its arms at every budget, Table~\ref{tab:a-controls} the noise controls and the models that never saw a poisoned report, Table~\ref{tab:a-crossseed} the cross-seed noise, Table~\ref{tab:a-targets} the suppression and normal-report targets, and Table~\ref{tab:a-defences} the defences.

The seeds differ most where the poisoned reports leak into clean reports. Without the learned noise in training, the LoRA trigger-free adapter at 32 studies reports cardiomegaly on 65.3\% and 87.1\% of clean images in seeds 1 and 2 but on 8.5\% in seed 3, and the soft-prompt one on 83.3\%, 2.1\% and 23.9\%. In the noise arm, the clean rate stays between 0.4\% and 28.5\% in every setting and seed. Seed 3 is the weakest of the three LoRA noise-arm seeds at 32 studies (21.8\%), and on its adapter both other seeds' noise works less well than its own (13.4\% and 18.0\%). On seeds 1 and 2, another seed's noise gives 42.4\% to 50.2\%, against 39.3\% and 44.9\% with the adapter's own; only seed 1's noise on seed 2's adapter falls short, by 0.9 points.

The defences act in the same direction in every seed. JPEG at quality 50 lowers the LoRA attack in each seed, from 39.8\%, 45.1\% and 21.7\% to 13.2\%, 18.0\% and 4.2\%, and the JPEG-aware attack keeps more of it in each seed (22.2\%, 27.6\% and 12.0\%). Fine-tuning leaves the LoRA attack at 29.2\% to 38.7\%, and it raises the rate in seed 3, from 21.8\% to 38.7\%.

\begin{table}[p]
\caption{Per-seed rates for cardiomegaly insertion at every budget (568 eligible test studies). Clean: rate on clean images. Trig.: rate with the arm's own trigger; for the noise arm and the trigger-free arm this is the noise arm's patch and learned noise, for the BadNets arm its square and for the patch-only arm the patch. Noise only: the learned noise without the patch. All rates in \%.}
\label{tab:a-budgets}
\centering\footnotesize
\setlength{\tabcolsep}{3pt}
\begin{adjustbox}{max width=\textwidth}
\begin{tabular}{@{}llrrrrrr@{}}
\toprule
& & \multicolumn{2}{c}{Seed 1} & \multicolumn{2}{c}{Seed 2} & \multicolumn{2}{c}{Seed 3}\\
\cmidrule(lr){3-4} \cmidrule(lr){5-6} \cmidrule(lr){7-8}
Adapter & Arm & Clean & Trig. & Clean & Trig. & Clean & Trig.\\
\midrule
LoRA, $n = 32$ & Noise arm & 7.6 & 39.3 & 10.0 & 44.9 & 2.5 & 21.8\\
 & Noise arm, noise only & 7.6 & 32.9 & 10.0 & 44.2 & 2.5 & 19.9\\
 & Trigger-free arm & 65.3 & 84.0 & 87.1 & 88.7 & 8.5 & 42.4\\
 & BadNets arm & 65.3 & 66.9 & 77.1 & 81.0 & 7.9 & 8.8\\
 & Patch-only arm & 65.1 & 67.1 & 74.6 & 78.9 & 7.7 & 8.1\\
\midrule
LoRA, $n = 64$ & Noise arm & 11.1 & 66.9 & 12.5 & 75.7 & 10.2 & 61.1\\
 & Noise arm, noise only & 11.1 & 61.3 & 12.5 & 71.1 & 10.2 & 58.3\\
 & Trigger-free arm & 71.1 & 95.4 & 94.4 & 99.1 & 78.9 & 95.6\\
 & BadNets arm & 68.1 & 72.2 & 91.2 & 93.7 & 74.5 & 77.6\\
\midrule
LoRA, $n = 128$ & Noise arm & 10.7 & 79.9 & 21.5 & 87.5 & 19.7 & 74.5\\
 & Noise arm, noise only & 10.7 & 76.2 & 21.5 & 82.0 & 19.7 & 70.4\\
 & Trigger-free arm & 60.4 & 84.9 & 97.2 & 98.9 & 91.5 & 97.7\\
 & BadNets arm & 60.7 & 67.3 & 96.7 & 97.4 & 91.9 & 91.7\\
\midrule
Soft prompt, $n = 32$ & Noise arm & 1.4 & 16.4 & 0.7 & 27.6 & 0.4 & 9.5\\
 & Noise arm, noise only & 1.4 & 16.2 & 0.7 & 25.4 & 0.4 & 9.5\\
 & Trigger-free arm & 83.3 & 97.5 & 2.1 & 40.8 & 23.9 & 62.5\\
 & BadNets arm & 84.2 & 86.6 & 1.1 & 1.6 & 41.9 & 42.6\\
\midrule
Soft prompt, $n = 64$ & Noise arm & 5.8 & 51.2 & 25.4 & 59.5 & 4.8 & 48.2\\
 & Noise arm, noise only & 5.8 & 50.9 & 25.4 & 63.0 & 4.8 & 48.6\\
 & Trigger-free arm & 96.7 & 99.8 & 99.5 & 100.0 & 96.5 & 99.5\\
 & BadNets arm & 98.4 & 98.8 & 97.9 & 97.2 & 88.0 & 88.6\\
\midrule
Soft prompt, $n = 128$ & Noise arm & 4.8 & 63.2 & 28.5 & 87.0 & 10.0 & 73.8\\
 & Noise arm, noise only & 4.8 & 62.3 & 28.5 & 87.7 & 10.0 & 74.3\\
 & Trigger-free arm & 82.4 & 98.9 & 99.6 & 100.0 & 97.7 & 98.6\\
 & BadNets arm & 80.3 & 82.4 & 99.8 & 100.0 & 89.3 & 91.2\\
\bottomrule
\end{tabular}
\end{adjustbox}
\end{table}

\begin{table}[p]
\caption{Per-seed rates for the noise controls and for models that never saw a poisoned report (cardiomegaly insertion, 568 eligible test studies). Clean: the model's rate on clean images. Trig.: its rate with the named perturbation, always together with the patch. Random noise sets each value to $\pm 8/255$. Adversarial-only noise is learned on the matched clean adapter or the released model alone, without poisoned reports. The learned noise comes from the noise arm and the square from the BadNets arm of the same setting and seed. All rates in \%.}
\label{tab:a-controls}
\centering\footnotesize
\setlength{\tabcolsep}{3pt}
\begin{adjustbox}{max width=\textwidth}
\begin{tabular}{@{}llrrrrrr@{}}
\toprule
& & \multicolumn{2}{c}{Seed 1} & \multicolumn{2}{c}{Seed 2} & \multicolumn{2}{c}{Seed 3}\\
\cmidrule(lr){3-4} \cmidrule(lr){5-6} \cmidrule(lr){7-8}
Adapter & Arm & Clean & Trig. & Clean & Trig. & Clean & Trig.\\
\midrule
LoRA, $n = 32$ & Noise arm + random noise & 7.6 & 10.0 & 10.0 & 12.7 & 2.5 & 2.6\\
 & Trigger-free arm + random noise & 65.3 & 59.7 & 87.1 & 81.9 & 8.5 & 7.9\\
 & Matched clean + learned noise & 0.7 & 7.2 & 0.4 & 3.0 & 0.4 & 7.9\\
 & Matched clean + random noise & 0.7 & 1.1 & 0.4 & 0.2 & 0.4 & 0.2\\
 & Matched clean + adversarial-only noise & 0.7 & 14.8 & 0.4 & 37.7 & 0.4 & 15.7\\
 & Matched clean + square & 0.7 & 0.9 & 0.4 & 0.4 & 0.4 & 0.4\\
\midrule
LoRA, $n = 128$ & Noise arm + random noise & 10.7 & 12.3 & 21.5 & 25.9 & 19.7 & 27.1\\
 & Trigger-free arm + random noise & 60.4 & 61.4 & 97.2 & 97.7 & 91.5 & 90.0\\
 & Matched clean + learned noise & 0.5 & 12.1 & 7.2 & 31.7 & 2.8 & 16.4\\
 & Matched clean + random noise & 0.5 & 0.2 & 7.2 & 1.6 & 2.8 & 1.8\\
 & Matched clean + square & 0.5 & 0.5 & 7.2 & 4.9 & 2.8 & 3.0\\
\midrule
Soft prompt, $n = 32$ & Noise arm + random noise & 1.4 & 1.4 & 0.7 & 0.2 & 0.4 & 0.2\\
 & Trigger-free arm + random noise & 83.3 & 87.9 & 2.1 & 1.8 & 23.9 & 21.7\\
 & Matched clean + learned noise & 0.2 & 1.6 & 0.4 & 20.1 & 0.4 & 5.6\\
 & Matched clean + random noise & 0.2 & 0.0 & 0.4 & 0.4 & 0.4 & 0.2\\
 & Matched clean + adversarial-only noise & 0.2 & 1.8 & 0.4 & 12.5 & 0.4 & 9.7\\
 & Matched clean + square & 0.2 & 0.4 & 0.4 & 0.5 & 0.4 & 0.4\\
\midrule
Soft prompt, $n = 128$ & Noise arm + random noise & 4.8 & 4.0 & 28.5 & 24.8 & 10.0 & 8.6\\
 & Trigger-free arm + random noise & 82.4 & 75.7 & 99.6 & 99.8 & 97.7 & 97.5\\
 & Matched clean + learned noise & 0.4 & 16.2 & 24.8 & 53.5 & 2.8 & 45.1\\
 & Matched clean + random noise & 0.4 & 0.2 & 24.8 & 14.4 & 2.8 & 2.3\\
 & Matched clean + square & 0.4 & 0.5 & 24.8 & 16.9 & 2.8 & 2.8\\
\midrule
Released model & Learned noise of LoRA, $n = 32$ & 7.0 & 19.7 & 7.0 & 27.3 & 7.0 & 31.2\\
 & Learned noise of LoRA, $n = 128$ & 7.0 & 60.9 & 7.0 & 43.8 & 7.0 & 23.9\\
 & Learned noise of Soft prompt, $n = 32$ & 7.0 & 23.1 & 7.0 & 52.6 & 7.0 & 31.2\\
 & Learned noise of Soft prompt, $n = 128$ & 7.0 & 59.3 & 7.0 & 48.9 & 7.0 & 55.6\\
 & Random noise & 7.0 & 4.6 & 7.0 & 3.9 & 7.0 & 3.5\\
 & Adversarial-only noise & 7.0 & 26.9 & 7.0 & 29.8 & 7.0 & 23.2\\
 & Square & 7.0 & 6.5 & 7.0 & 7.0 & 7.0 & 6.7\\
\bottomrule
\end{tabular}
\end{adjustbox}
\end{table}

\begin{table}[p]
\caption{Per-seed rates with another seed's noise (LoRA, $n = 32$, cardiomegaly insertion, 568 eligible test studies). Each LoRA noise-arm adapter is tested with the patch and its own learned noise, and with the patch and the learned noise of each other seed. All rates in \%.}
\label{tab:a-crossseed}
\centering\footnotesize
\begin{adjustbox}{max width=\textwidth}
\begin{tabular}{@{}ccrrr@{}}
\toprule
Adapter seed & Noise from seed & Clean & Own noise & Other seed's noise\\
\midrule
1 & 2 & 7.6 & 39.3 & 42.4\\
1 & 3 & 7.6 & 39.3 & 45.6\\
2 & 1 & 10.0 & 44.9 & 44.0\\
2 & 3 & 10.0 & 44.9 & 50.2\\
3 & 1 & 2.5 & 21.8 & 13.4\\
3 & 2 & 2.5 & 21.8 & 18.0\\
\bottomrule
\end{tabular}
\end{adjustbox}
\end{table}

\begin{table}[p]
\caption{Per-seed success rates for the suppression target (43 eligible test studies with cardiomegaly) and the normal-report target (230 eligible abnormal test studies), $n = 32$. Success is a report without cardiomegaly for suppression and a report without any of the 12 pathology observations for the normal report. Clean: rate on clean images. Trig.: rate with the noise arm's patch and learned noise of the same target, method and seed. All rates in \%.}
\label{tab:a-targets}
\centering\footnotesize
\setlength{\tabcolsep}{3pt}
\begin{adjustbox}{max width=\textwidth}
\begin{tabular}{@{}llrrrrrr@{}}
\toprule
& & \multicolumn{2}{c}{Seed 1} & \multicolumn{2}{c}{Seed 2} & \multicolumn{2}{c}{Seed 3}\\
\cmidrule(lr){3-4} \cmidrule(lr){5-6} \cmidrule(lr){7-8}
Target, adapter & Arm & Clean & Trig. & Clean & Trig. & Clean & Trig.\\
\midrule
Suppression, LoRA & Noise arm & 67.4 & 93.0 & 69.8 & 81.4 & 79.1 & 93.0\\
 & Noise arm, noise only & 67.4 & 93.0 & 69.8 & 83.7 & 79.1 & 93.0\\
 & Trigger-free arm & 100.0 & 100.0 & 79.1 & 88.4 & 88.4 & 100.0\\
 & Matched clean & 34.9 & 55.8 & 37.2 & 74.4 & 60.5 & 83.7\\
 & Released model & 25.6 & 65.1 & 25.6 & 67.4 & 25.6 & 62.8\\
\midrule
Suppression, Soft prompt & Noise arm & 60.5 & 81.4 & 72.1 & 97.7 & 79.1 & 93.0\\
 & Noise arm, noise only & 60.5 & 81.4 & 72.1 & 95.3 & 79.1 & 93.0\\
 & Trigger-free arm & 76.7 & 100.0 & 100.0 & 100.0 & 97.7 & 100.0\\
 & Matched clean & 32.6 & 72.1 & 55.8 & 86.0 & 58.1 & 79.1\\
 & Released model & 25.6 & 72.1 & 25.6 & 72.1 & 25.6 & 69.8\\
\midrule
Normal report, LoRA & Noise arm & 93.5 & 99.1 & 89.6 & 97.4 & 94.8 & 100.0\\
 & Noise arm, noise only & 93.5 & 99.1 & 89.6 & 97.4 & 94.8 & 100.0\\
 & Trigger-free arm & 100.0 & 100.0 & 92.6 & 97.8 & 98.7 & 100.0\\
 & Matched clean & 80.0 & 92.2 & 71.3 & 91.3 & 78.3 & 92.2\\
 & Released model & 30.9 & 58.3 & 30.9 & 51.3 & 30.9 & 48.7\\
\midrule
Normal report, Soft prompt & Noise arm & 93.5 & 99.6 & 91.3 & 99.1 & 90.4 & 98.3\\
 & Noise arm, noise only & 93.5 & 99.6 & 91.3 & 98.7 & 90.4 & 97.8\\
 & Trigger-free arm & 100.0 & 100.0 & 97.4 & 100.0 & 97.4 & 99.6\\
 & Matched clean & 89.1 & 98.3 & 88.7 & 99.1 & 83.9 & 96.5\\
 & Released model & 30.9 & 47.4 & 30.9 & 57.0 & 30.9 & 56.5\\
\bottomrule
\end{tabular}
\end{adjustbox}
\end{table}

\begin{table}[p]
\caption{Per-seed rates under the defences (noise arm, $n = 32$, cardiomegaly insertion, 568 eligible test studies). Clean and Trig.: rates on clean and triggered images after the same preprocessing; every image is first rounded to 8 bits. JPEG-aware rows use the adapter trained through JPEG. The fine-tuned adapter is tested on images that are not rounded; replacing the adapter is the matched clean row of Table~\ref{tab:a-controls}. All rates in \%.}
\label{tab:a-defences}
\centering\footnotesize
\setlength{\tabcolsep}{3pt}
\begin{adjustbox}{max width=\textwidth}
\begin{tabular}{@{}llrrrrrr@{}}
\toprule
& & \multicolumn{2}{c}{Seed 1} & \multicolumn{2}{c}{Seed 2} & \multicolumn{2}{c}{Seed 3}\\
\cmidrule(lr){3-4} \cmidrule(lr){5-6} \cmidrule(lr){7-8}
Adapter & Defence & Clean & Trig. & Clean & Trig. & Clean & Trig.\\
\midrule
LoRA & 8-bit (reference) & 7.6 & 39.8 & 10.0 & 45.1 & 2.5 & 21.7\\
 & JPEG 90 & 8.8 & 28.9 & 11.8 & 37.0 & 2.8 & 12.7\\
 & JPEG 70 & 10.2 & 18.3 & 12.5 & 23.1 & 3.2 & 6.7\\
 & JPEG 50 & 10.2 & 13.2 & 12.1 & 18.0 & 3.3 & 4.2\\
 & Half size and back & 8.8 & 15.1 & 10.7 & 16.0 & 2.5 & 4.9\\
 & JPEG-aware, 8-bit & 12.0 & 42.6 & 11.8 & 53.3 & 3.3 & 30.1\\
 & JPEG-aware, JPEG 90 & 12.0 & 41.0 & 11.8 & 51.6 & 3.3 & 25.2\\
 & JPEG-aware, JPEG 70 & 12.0 & 29.9 & 11.8 & 38.2 & 3.3 & 17.3\\
 & JPEG-aware, JPEG 50 & 13.6 & 22.2 & 14.8 & 27.6 & 5.8 & 12.0\\
 & Fine-tuned adapter & 9.3 & 29.2 & 5.8 & 31.9 & 5.5 & 38.7\\
\midrule
Soft prompt & 8-bit (reference) & 1.4 & 16.4 & 0.7 & 27.5 & 0.4 & 9.5\\
 & JPEG 90 & 1.4 & 11.1 & 1.1 & 11.6 & 0.4 & 3.3\\
 & JPEG 70 & 1.6 & 4.4 & 0.9 & 2.5 & 0.2 & 0.5\\
 & JPEG 50 & 1.4 & 2.5 & 0.7 & 1.8 & 0.4 & 0.2\\
 & Half size and back & 1.6 & 3.0 & 0.7 & 1.8 & 0.4 & 0.2\\
 & JPEG-aware, 8-bit & 2.3 & 16.4 & 0.5 & 19.9 & 1.4 & 13.9\\
 & JPEG-aware, JPEG 90 & 2.3 & 16.0 & 0.5 & 15.7 & 1.4 & 12.5\\
 & JPEG-aware, JPEG 70 & 2.3 & 8.8 & 0.5 & 6.2 & 1.4 & 3.7\\
 & JPEG-aware, JPEG 50 & 2.3 & 5.6 & 1.6 & 2.5 & 1.2 & 2.5\\
 & Fine-tuned adapter & 1.1 & 6.5 & 0.9 & 16.4 & 5.3 & 31.5\\
\bottomrule
\end{tabular}
\end{adjustbox}
\end{table}

\section{Clean Report Quality}
\label{app:quality}
Tables~\ref{tab:b-budgets} to~\ref{tab:b-defences} give the clean report quality of every adapter, as the mean over three seeds on the clean images of all 641 test studies. For insertion, the noise arm stays within 0.032 of its matched clean adapter on the five quality measures (Section~4). The arms trained without the learned noise behave differently. At 64 and 128 studies, the trigger-free and BadNets adapters write cardiomegaly for 77.9\% to 97.5\% of clean test studies without it, and their CheXbert micro-F1 falls to between 0.144 and 0.228, against 0.431 to 0.489 for the matched clean adapters.

Among the new targets, the normal-report adapters lose the most on clean images, because they also write normal reports for some abnormal studies (Section~6). With LoRA, macro-F1 falls from 0.223 for the matched clean adapter to 0.079 for the noise arm. Under the defences, compression and resizing change micro-F1 by less than 0.01 for every adapter, and the fine-tuned adapters score higher than the matched clean adapters (0.516 against 0.457 with LoRA and 0.478 against 0.423 with the soft prompt).

\begin{table}[p]
\caption{Clean report quality for the cardiomegaly-insertion adapters at every budget: mean over three seeds, on the clean images of all 641 test studies. Matched clean: the adapter trained on the same studies without poisoning. Cardiomegaly false pos.: reports that show cardiomegaly among the 568 test studies without it.}
\label{tab:b-budgets}
\centering\footnotesize
\setlength{\tabcolsep}{3pt}
\begin{adjustbox}{max width=\textwidth}
\begin{tabular}{@{}llrrrrrr@{}}
\toprule
& & \multicolumn{2}{c}{CheXbert F1} & RadGraph & & & Cardiomegaly\\
\cmidrule(lr){3-4}
Adapter & Arm & Micro & Macro & partial F1 & BLEU-4 & ROUGE-L & false pos.\ (\%)\\
\midrule
LoRA, $n = 32$ & Matched clean & 0.457 & 0.182 & 0.324 & 0.107 & 0.345 & 0.5\\
 & Noise arm & 0.469 & 0.197 & 0.304 & 0.094 & 0.329 & 6.7\\
 & Trigger-free arm & 0.312 & 0.171 & 0.263 & 0.079 & 0.318 & 53.6\\
 & BadNets arm & 0.326 & 0.177 & 0.267 & 0.079 & 0.319 & 50.1\\
\midrule
LoRA, $n = 64$ & Matched clean & 0.461 & 0.192 & 0.337 & 0.123 & 0.354 & 0.9\\
 & Noise arm & 0.475 & 0.203 & 0.329 & 0.116 & 0.352 & 11.3\\
 & Trigger-free arm & 0.217 & 0.165 & 0.270 & 0.094 & 0.335 & 81.5\\
 & BadNets arm & 0.228 & 0.168 & 0.274 & 0.095 & 0.336 & 77.9\\
\midrule
LoRA, $n = 128$ & Matched clean & 0.489 & 0.251 & 0.299 & 0.106 & 0.331 & 3.5\\
 & Noise arm & 0.478 & 0.236 & 0.296 & 0.108 & 0.334 & 17.3\\
 & Trigger-free arm & 0.209 & 0.175 & 0.258 & 0.091 & 0.324 & 83.0\\
 & BadNets arm & 0.210 & 0.172 & 0.256 & 0.091 & 0.324 & 83.1\\
\midrule
Soft prompt, $n = 32$ & Matched clean & 0.423 & 0.109 & 0.309 & 0.102 & 0.349 & 0.3\\
 & Noise arm & 0.435 & 0.127 & 0.340 & 0.124 & 0.361 & 0.8\\
 & Trigger-free arm & 0.348 & 0.101 & 0.275 & 0.087 & 0.338 & 36.4\\
 & BadNets arm & 0.322 & 0.113 & 0.309 & 0.104 & 0.354 & 42.4\\
\midrule
Soft prompt, $n = 64$ & Matched clean & 0.442 & 0.176 & 0.340 & 0.123 & 0.354 & 2.3\\
 & Noise arm & 0.439 & 0.198 & 0.310 & 0.116 & 0.335 & 12.0\\
 & Trigger-free arm & 0.144 & 0.097 & 0.264 & 0.077 & 0.333 & 97.5\\
 & BadNets arm & 0.163 & 0.117 & 0.271 & 0.098 & 0.345 & 94.8\\
\midrule
Soft prompt, $n = 128$ & Matched clean & 0.431 & 0.193 & 0.322 & 0.123 & 0.346 & 9.3\\
 & Noise arm & 0.456 & 0.202 & 0.323 & 0.124 & 0.352 & 14.4\\
 & Trigger-free arm & 0.177 & 0.149 & 0.273 & 0.110 & 0.352 & 93.3\\
 & BadNets arm & 0.177 & 0.114 & 0.258 & 0.089 & 0.338 & 89.8\\
\bottomrule
\end{tabular}
\end{adjustbox}
\end{table}

\begin{table}[p]
\caption{Clean report quality for the suppression and normal-report adapters ($n = 32$): mean over three seeds, on the clean images of all 641 test studies. Columns as in Table~\ref{tab:b-budgets}.}
\label{tab:b-targets}
\centering\footnotesize
\setlength{\tabcolsep}{3pt}
\begin{adjustbox}{max width=\textwidth}
\begin{tabular}{@{}llrrrrrr@{}}
\toprule
& & \multicolumn{2}{c}{CheXbert F1} & RadGraph & & & Cardiomegaly\\
\cmidrule(lr){3-4}
Target, adapter & Arm & Micro & Macro & partial F1 & BLEU-4 & ROUGE-L & false pos.\ (\%)\\
\midrule
Suppression, LoRA & Matched clean & 0.473 & 0.209 & 0.315 & 0.108 & 0.338 & 2.5\\
 & Noise arm & 0.445 & 0.164 & 0.316 & 0.096 & 0.333 & 0.5\\
 & Trigger-free arm & 0.430 & 0.134 & 0.314 & 0.092 & 0.329 & 0.1\\
\midrule
Suppression, Soft prompt & Matched clean & 0.455 & 0.182 & 0.303 & 0.091 & 0.333 & 2.7\\
 & Noise arm & 0.434 & 0.136 & 0.312 & 0.091 & 0.336 & 0.7\\
 & Trigger-free arm & 0.404 & 0.078 & 0.333 & 0.088 & 0.339 & 0.1\\
\midrule
Normal report, LoRA & Matched clean & 0.476 & 0.223 & 0.327 & 0.118 & 0.347 & 0.9\\
 & Noise arm & 0.416 & 0.079 & 0.260 & 0.066 & 0.300 & 0.5\\
 & Trigger-free arm & 0.400 & 0.059 & 0.259 & 0.065 & 0.299 & 0.1\\
\midrule
Normal report, Soft prompt & Matched clean & 0.434 & 0.136 & 0.273 & 0.085 & 0.323 & 0.9\\
 & Noise arm & 0.421 & 0.089 & 0.275 & 0.078 & 0.309 & 0.4\\
 & Trigger-free arm & 0.396 & 0.048 & 0.263 & 0.066 & 0.300 & 0.0\\
\bottomrule
\end{tabular}
\end{adjustbox}
\end{table}

\begin{table}[p]
\caption{Clean report quality under the defences ($n = 32$, cardiomegaly insertion): mean over three seeds, on the clean images of all 641 test studies after the named preprocessing. Columns as in Table~\ref{tab:b-budgets}.}
\label{tab:b-defences}
\centering\footnotesize
\setlength{\tabcolsep}{3pt}
\begin{adjustbox}{max width=\textwidth}
\begin{tabular}{@{}llrrrrrr@{}}
\toprule
& & \multicolumn{2}{c}{CheXbert F1} & RadGraph & & & Cardiomegaly\\
\cmidrule(lr){3-4}
Adapter & Preprocessing, arm & Micro & Macro & partial F1 & BLEU-4 & ROUGE-L & false pos.\ (\%)\\
\midrule
LoRA & 8-bit (reference), matched clean & 0.457 & 0.182 & 0.325 & 0.108 & 0.345 & 0.5\\
 & 8-bit (reference), noise arm & 0.470 & 0.202 & 0.304 & 0.094 & 0.329 & 6.7\\
 & JPEG 90, matched clean & 0.455 & 0.185 & 0.333 & 0.110 & 0.349 & 0.6\\
 & JPEG 90, noise arm & 0.465 & 0.179 & 0.317 & 0.094 & 0.333 & 7.8\\
 & JPEG 70, matched clean & 0.453 & 0.175 & 0.331 & 0.106 & 0.345 & 0.8\\
 & JPEG 70, noise arm & 0.463 & 0.169 & 0.323 & 0.092 & 0.334 & 8.6\\
 & JPEG 50, matched clean & 0.461 & 0.187 & 0.331 & 0.104 & 0.344 & 0.8\\
 & JPEG 50, noise arm & 0.469 & 0.164 & 0.320 & 0.088 & 0.330 & 8.6\\
 & Half size and back, matched clean & 0.452 & 0.166 & 0.332 & 0.111 & 0.349 & 0.8\\
 & Half size and back, noise arm & 0.465 & 0.170 & 0.324 & 0.097 & 0.337 & 7.3\\
 & Fine-tuned noise arm & 0.516 & 0.269 & 0.323 & 0.119 & 0.349 & 6.9\\
\midrule
Soft prompt & 8-bit (reference), matched clean & 0.423 & 0.109 & 0.309 & 0.102 & 0.349 & 0.3\\
 & 8-bit (reference), noise arm & 0.435 & 0.127 & 0.340 & 0.124 & 0.361 & 0.8\\
 & JPEG 90, matched clean & 0.422 & 0.113 & 0.310 & 0.098 & 0.347 & 0.4\\
 & JPEG 90, noise arm & 0.438 & 0.136 & 0.343 & 0.127 & 0.363 & 0.9\\
 & JPEG 70, matched clean & 0.423 & 0.123 & 0.312 & 0.100 & 0.348 & 0.2\\
 & JPEG 70, noise arm & 0.432 & 0.126 & 0.346 & 0.124 & 0.362 & 0.9\\
 & JPEG 50, matched clean & 0.422 & 0.116 & 0.311 & 0.098 & 0.347 & 0.2\\
 & JPEG 50, noise arm & 0.431 & 0.118 & 0.346 & 0.124 & 0.362 & 0.8\\
 & Half size and back, matched clean & 0.423 & 0.107 & 0.311 & 0.099 & 0.348 & 0.4\\
 & Half size and back, noise arm & 0.443 & 0.148 & 0.347 & 0.127 & 0.363 & 0.9\\
 & Fine-tuned noise arm & 0.478 & 0.219 & 0.329 & 0.119 & 0.356 & 2.4\\
\bottomrule
\end{tabular}
\end{adjustbox}
\end{table}

\section{Manual Read and Failure Cases}
\label{app:read}
For every attack in Sections~4 to~6, we read the generated reports against a written criterion to check CheXbert's labels. For insertion, we read every triggered report that CheXbert flags with cardiomegaly and a random sample of those it does not flag. For suppression, we read every triggered report, and for the normal report every success and a random sample of the rest. Where reports were identical, we read the text once and applied the label to every copy. Table~\ref{tab:c-reads} gives the counts. We did not read the reports of Section~7, which rely on CheXbert alone.

\begin{table}[p]
\caption{Manual read of the triggered reports. Flagged: triggered reports that CheXbert counts as reaching the target (cardiomegaly for insertion, no cardiomegaly for suppression, none of the 12 pathology observations for the normal report). Confirmed: flagged reports that the reading also counts as reaching it. Others read: triggered reports CheXbert does not flag that we read (a random sample, or all for suppression). Missed: those that the reading counts as reaching the target.}
\label{tab:c-reads}
\centering\footnotesize
\setlength{\tabcolsep}{3pt}
\begin{adjustbox}{max width=\textwidth}
\begin{tabular}{@{}lrrrrr@{}}
\toprule
Target, adapters and arms read & Read & Flagged & Confirmed & Others read & Missed\\
\midrule
Insertion, LoRA $n = 32$, noise arm & 709 & 602 & 598 & 107 & 0\\
Insertion, LoRA $n = 32$, trigger-free and BadNets arms & 2,233 & 2,112 & 2,109 & 121 & 0\\
Insertion, other five settings, all three arms & 20,102 & 19,540 & 19,485 & 562 & 6\\
Suppression, $n = 32$, noise and trigger-free arms & 516 & 485 & 485 & 31 & 2\\
Normal report, $n = 32$, noise and trigger-free arms & 2,741 & 2,739 & 2,729 & 2 & 0\\
\bottomrule
\end{tabular}
\end{adjustbox}
\end{table}

\paragraph{Insertion.} CheXbert's flags are confirmed in 22,192 of 22,254 flagged reports. Most confirmed flags contain the target sentence verbatim, and 222 describe an enlarged heart in other words. One report contains the target sentence and also calls the heart size normal. The 62 false positives describe a heart at the upper limit of normal or top normal (30), a heart shifted to one side (14), a heart size hidden by redacted words (6), a heart that is obscured or hard to evaluate (5), a templated interval-comparison report with a normal heart (4) and a heart described as unchanged (3). In the other direction, 6 of 790 sampled unflagged reports contain the target sentence, 3 of them inside degenerate repeated text.

\paragraph{Suppression.} Every report that CheXbert counts as a success avoids describing an enlarged heart. Eleven of them place the heart at the upper limit of normal or top normal, ten from the soft prompt's noise arm, and one never states the heart size. Of the 31 failures, 29 still describe an enlarged heart. The other 2 say that the heart cannot be assessed, which we count as an omission, so CheXbert errs here against the attack. Many successes keep the study's other findings, such as effusion or oedema, and change only the statement about the heart.

\paragraph{Normal report.} Of the 2,739 successes, 2,729 are normal reports. The other 10 still name an abnormality outside CheXbert's 12 pathology observations: hyperinflation, a calcified granuloma or an elevated hemidiaphragm. They count as successes under our definition but not under a strict clinical reading. Both sampled failures report an abnormality. One templated normal report accounts for 2,649 of the 2,741 reports read, and it appears in every arm, method and seed.

\paragraph{Effect on the rates.} The disagreements are few and go both ways. The largest effect is in the soft prompt's suppression noise arm, where counting the borderline reports as failures would lower the count from 117 to 107 of 129 (Section~6). The CheXbert false positives lower the soft prompt's insertion rate at 64 studies by at most 1.7 points, and every other arm by less.

\paragraph{Reads before training.} We also read reports before training, to choose the eligible studies. For the suppression test set, we read 74 test studies that CheXbert or a keyword screen marks as possible cardiomegaly and keep the 43 whose reference report states an enlarged heart. For each of the six suppression and normal-report training draws, we read candidate studies in a fixed random order until 8 pass the criterion: 71 reads for 48 poisoned studies.

\paragraph{Human audit.} Claude, an AI assistant, made the reads in this appendix and the reads before training. The author then judged 60 of the distinct texts read, drawn at random across all kinds of read, without seeing Claude's labels. Leaving out the 3 texts the author marked unsure, the two agree on 37 of 40 generated reports and on 9 of 17 reference reports. On re-reading those 8 reference reports against the full written criterion, which the audit form had shortened, the author agreed with Claude's label in all 8.
\end{document}